\documentclass[10pt,twocolumn,letterpaper]{article}
\usepackage[pagenumbers]{cvpr}
\usepackage{fix-cm}
\usepackage{amsmath,amssymb,amsthm,mathtools}
\usepackage{graphicx,booktabs,multirow}
\usepackage{algorithm}
\usepackage{algpseudocode}
\usepackage{tikz}
\usetikzlibrary{arrows.meta,positioning,calc,fit,backgrounds}
\usepackage{microtype}

\newtheorem{proposition}{Proposition}

\newtheorem{theorem}{Theorem}

\newcommand{\E}{\mathbb E}

\newcommand{\ind}{\mathbf 1}

\definecolor{ink}{HTML}{17324D}
\definecolor{vision}{HTML}{267FA3}
\definecolor{contact}{HTML}{C27835}
\definecolor{lightblue}{HTML}{EDF5FA}
\definecolor{lightorange}{HTML}{FBF2E8}

\usepackage{xspace,placeins}
\definecolor{cvprblue}{rgb}{0.21,0.49,0.74}
\usepackage[breaklinks,colorlinks,allcolors=cvprblue]{hyperref}

\hypersetup{pdftitle={CoRe: Cooperative Refresh Games for Contact-Rich Visual Manipulation},pdfauthor={Mingyu Ma, Zejian Kang, Xiangru Huang, Wenzhong Li},bookmarksnumbered=true}
\title{CoRe: Cooperative Refresh Games for Contact-Rich Visual Manipulation}
\author{Mingyu Ma$^{1}$\qquad Zejian Kang$^{2,3}$\qquad Xiangru Huang$^{3}$\qquad Wenzhong Li$^{1*}$\\[3pt]
{\normalsize $^{1}$Northwestern Polytechnical University\qquad $^{2}$Zhejiang University\qquad $^{3}$Westlake University}\\[2pt]
{\small\ttfamily mamingyu@mail.nwpu.edu.cn\qquad kangzejian@westlake.edu.cn}\\
{\small\ttfamily huangxiangru@westlake.edu.cn\qquad liwenzhong@nwpu.edu.cn}\\[1pt]
{\small $^*$Corresponding author}}
\makeatletter
\def\@maketitle{%
\begin{center}
{\Large\bfseries\@title\par}
\medskip
{\large\begin{tabular}{@{}c@{}}\@author\end{tabular}\par}
\end{center}
\par\noindent\begin{minipage}{\textwidth}\centering
\def\@captype{figure}\captionsetup{hypcap=false}%
\includegraphics[width=.90\linewidth]{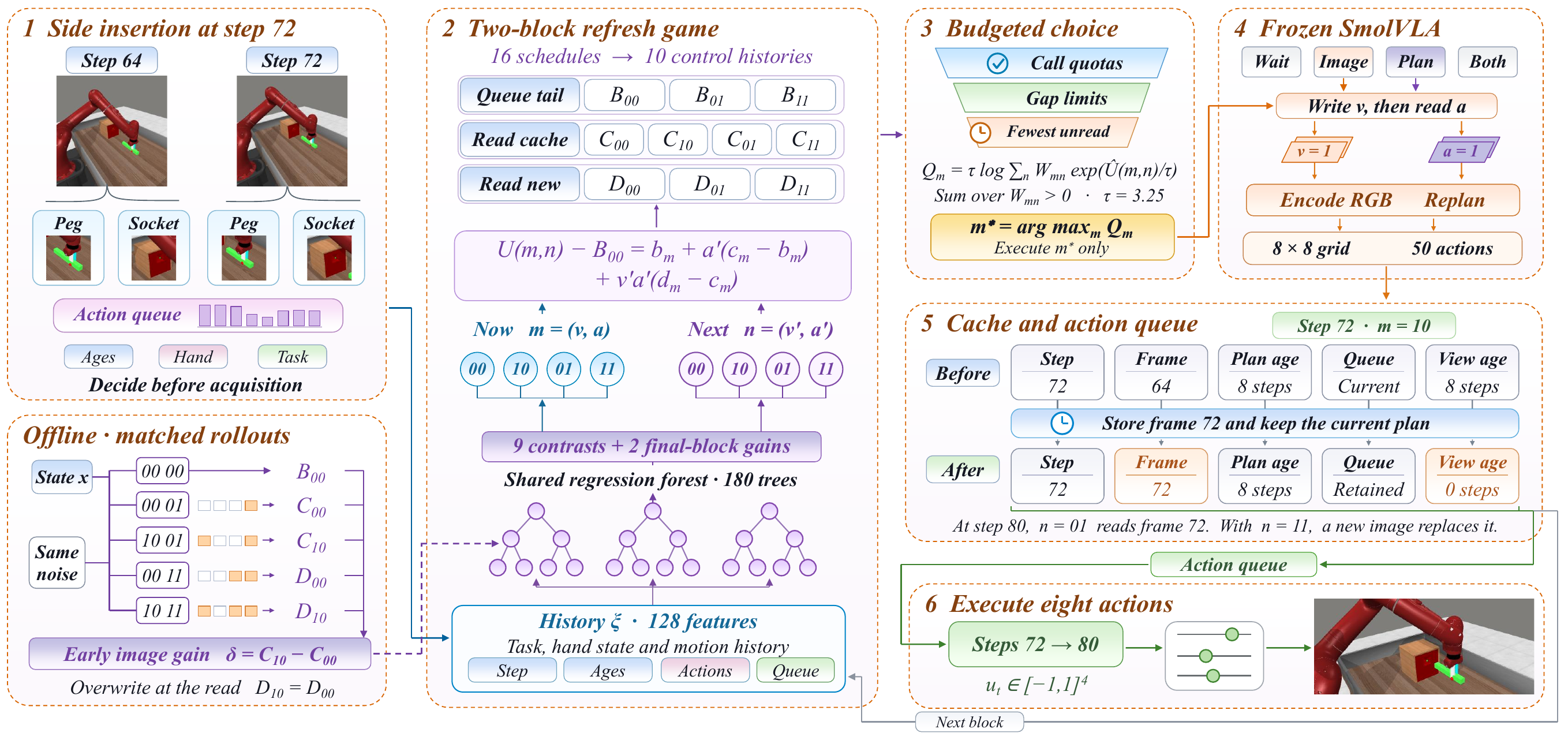}\par
\caption{\textbf{CoRe learns when a stored image changes control.} In Meta-World side insertion, storing frame 72 keeps eight actions fixed. At step 80, using frame 72 instead of 64 adds 0.544 return. A fresh view erases the gain.}
\label{fig:main}
\end{minipage}\par\smallskip}
\makeatother
\begin{document}
\setlength{\textfloatsep}{12pt plus 2pt minus 2pt}
\setlength{\dbltextfloatsep}{12pt plus 2pt minus 2pt}
\maketitle
\begin{abstract}
A robot can overwrite an image before its planner uses it. CoRe models camera and planning calls as a cooperative game and values each image by the actions it changes. Matched interventions vary the image at a future read while holding the intervening motion fixed. Sixteen two-block schedules yield ten distinct read histories. Their payoffs reveal a three-way interaction between acquisition, overwrite and planning. CoRe counts schedules that minimize unread images and uses predicted returns to choose the next operation. On 300 paired trials, this constraint eliminates 389 unused acquisitions and adds 25 hits over unrestricted scheduling. Across 396 trials including these 300, CoRe ranks first among seven schedules with 294 hits, 225 final successes and 684.65 mean return. It reaches 12 more goals than periodic planning at equal network cost. When camera and planner calls must occupy separate blocks, using every image can delay the next plan. Minimizing image age during execution then raises hits from 53 to 62 on 96 new trials. When refreshing half the grid, CoRe reaches 107 of 150 goals. The best of 15 adapted selectors reaches 97.
\end{abstract}
\begin{figure*}[t]
\centering
\includegraphics[width=\textwidth]{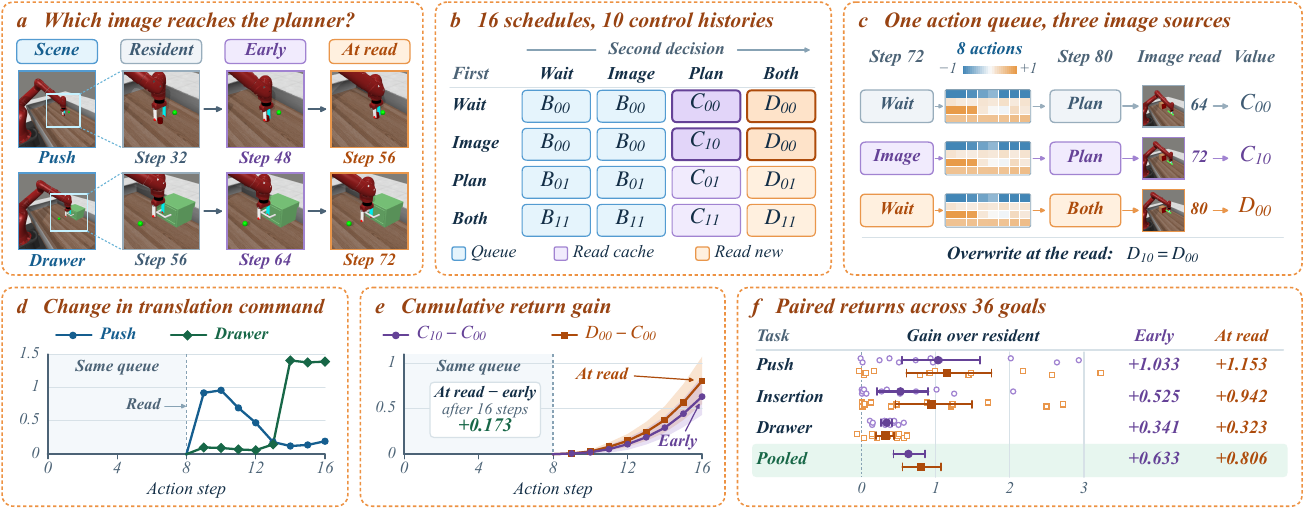}
\caption{\textbf{When does an early image change control?} (a) Matched views of pushing and drawer opening. (b) Repeated symbols mark identical control histories. (c) In side insertion, the same eight commands (rows encode $x,y,z$ and grip) precede reads of frame 64, 72 or 80. (d) In (a), the mean Euclidean gap between translation commands from early and resident views peaks sooner for pushing. (e,f) Return gains over the resident view. Open markers show goals, filled markers show means, and bands and bars give 95\% bootstrap intervals over goals.}
\label{fig:readgame}
\end{figure*}
\section{Introduction}
A robot carrying a peg can save a view now or wait until the peg reaches the socket. In either case it executes the same eight queued commands. At the next planning call, changing only the image can change the approach to the socket (Fig.~\ref{fig:readgame}c). The robot has to decide when to look before it knows what the new view will show.

A vision--language--action policy such as SmolVLA~\cite{SmolVLA} predicts many commands from one image. Caching and fusion reuse visual information~\cite{M01,lac,M02}. Action chunking reuses plans~\cite{black2025rtc,M17,M18,M19}. Several images may compete for one planning call, or several plans may draw on one stored view. Even at fixed call counts, the order determines which observations influence motion.

CoRe treats writes and reads as players in a cooperative game. Matched branches hold motion fixed and change the image available to the next plan. The read can occur in the same block or several blocks later. Counting feasible continuations tells us when that credit can change the next operation.

At equal network cost CoRe reaches 12 more goals than periodic planning on 396 resets. When the camera and planner must take turns, we derive the lowest possible age of the image behind a command.

Our main contributions are summarized as follows:\nopagebreak[4]
\begin{itemize}
\item \textbf{Learning the value of a delayed read.} We identify the ten control histories behind sixteen schedules and derive the interaction between writing, overwriting and reading that distinguishes them.
\item \textbf{Allocating images and plans.} We count schedules that minimize unread images and derive when the predicted gain from a delayed read changes the next decision.
\item \textbf{Selecting what to retain.} We measure a feature's contribution to two successive plans. Once visual feedback ends, we pack the remaining updates to reduce maintenance work at identical actions.
\end{itemize}

\section{Related work}
\paragraph{Visual reuse and selection}
Temporal caches~\cite{M01,lac}, token fusion~\cite{M02} and joint scheduling and pruning~\cite{spvla} reduce visual work. Diversity~\cite{M06,M08,M09}, instruction relevance and action sensitivity~\cite{M03,M13,M15} guide selection. We fix the write count and retain the last feature at each unselected position. The resulting grid can mix observations from many steps.

\paragraph{When to replan}
A controller can overlap planning with execution~\cite{black2025rtc} or adjust the horizon using attention~\cite{M17}, denoising geometry~\cite{M18} or action uncertainty~\cite{M19}. Query age measures freshness at consumption~\cite{chiariotti2022query}. CoRe can acquire early or replan from a saved image.

\paragraph{Interactions in sequential control}
Cooperative games quantify individual and joint contributions~\cite{shapley,marichal,faithshap}. Counterfactual trajectories trace modality effects through control~\cite{impact}. We use the fact that an overwritten image has no effect before its first read to identify equivalent interventions.
\section{Which observations influence the robot?}
\label{sec:game}

\subsection{A control game over writes and reads}
A decision state $x$ contains the robot and object states, the cached visual features and their capture times, and the remaining action queue. We restore $x$ to generate training targets. At deployment the scheduler observes a history $\xi$ defined in Sec.~\ref{sec:learn-option}. The planner and its weights stay fixed. A decision opens two possible operations.
\begin{itemize}\setlength{\itemsep}{1pt}\setlength{\topsep}{2pt}
\item A \emph{write} ($v=1$) acquires an image and replaces the visual cache. Otherwise the old features persist.
\item A \emph{read} ($a=1$) calls the planner with the resulting cache, the hand state and the instruction. The new queue replaces the previous one. With $a=0$ the robot continues the current queue.
\end{itemize}
After choosing $(v,a)$ the robot executes one block of commands. For example, $10$ stores a view during motion and $01$ replans from the saved view. Each block spans eight control steps in the manipulation tasks.

Over a fixed window, the players are the camera and planner operations at their respective times. A coalition specifies exactly which operations run. All interventions start from that state and share exogenous noise indexed by time. For a schedule $S$, fixed planner $\pi$, shared random draws $\omega$ and horizon $K$, the game is
\begin{equation}
 G_x(S)=\E_{\omega}\!\left[\sum_{t=1}^{K}
 \big(r_t^\pi(S;\omega)-r_t^\pi(\varnothing;\omega)\big)\right].
 \label{eq:game}
\end{equation}
Here $r_t^\pi$ is the task reward. The empty coalition continues the original queue. We count requests separately because two coalitions can execute the same motion at different costs.

\subsection{Ten histories for sixteen schedules}
\label{sec:twoStream}
Let $m=(v,a)$ and $n=(v',a')$ be consecutive choices. For now, the window has two blocks, the initial queue spans both blocks, and an acquisition affects the trajectory only through a planner read. Write $U(m,n)$ for the expected two-block return before subtracting the queue baseline. Define three continuations for each $m$,
\begin{equation}
 \begin{aligned}
 B_m &= U(m,00)=U(m,10),\\
 C_m &= U(m,01),\qquad D_m=U(m,11).
 \end{aligned}
 \label{eq:paths}
\end{equation}
Here $B$ uses the queue tail, $C$ reads the saved cache and $D$ takes a new image at the second read.

\begin{proposition}[Observable control histories]\label{prop:classes}
The sixteen schedules have ten distinct histories of planner calls and image sources. Every normalized return consistent with these histories has a unique representation in nine coordinates.
\end{proposition}

For $(b_m,c_m,d_m)=(B_m,C_m,D_m)-B_{00}(1,1,1)$, the normalized game is
\begin{equation}
 \begin{aligned}
 U(m,n)-B_{00}={}& b_m+a'(c_m-b_m)\\
                 &+v'a'(d_m-c_m).
 \end{aligned}
 \label{eq:readgame}
\end{equation}
The respective bases for $b,c,d$ are $(a,va)$, $(1,v,a,va)$ and $(1,a,va)$. For example, the coefficient of $va$ in $c$ is $C_{11}-C_{10}-C_{01}+C_{00}$. Identical histories share a label and each label is an executable intervention.
\begin{proof}
Without a second read, a second write cannot affect either block. Without a first read, the first block follows the initial queue regardless of the first write. Hence $B_{00}=B_{10}$ and $D_{00}=D_{10}$. The three $B$, four $C$ and three $D$ histories differ in at least one call time or image source. Subtracting $B_{00}$ leaves nine free values. The planner may assign equal returns to further histories.
\end{proof}
\subsection{Why a delayed read changes interaction order}
Consider two arms that continue the same motion, one storing a new image and the other retaining the old one. Let $\delta=C_{10}-C_{00}$. Their return difference is
\begin{equation}
 U(10,n)-U(00,n)=\delta\,a'(1-v').
 \label{eq:prefetch}
\end{equation}
The gain vanishes when the next call skips planning or overwrites the earlier view. A model that scores a write only by its effect on the current command therefore assigns zero to both branches.

\begin{theorem}[Interaction order and physical ties]\label{thm:reader}
On the slice $a=0$, the best quadratic approximation in the three remaining decision bits has worst-case error $|\delta|/8$. If it gives identical scores to schedules with the same read history, the best worst-case error is $|\delta|/2$.
\end{theorem}

\begin{proof}
For $a=0$, only the term $\delta va'(1-v')$ in the payoff requires degree three. A quadratic has zero alternating difference over the eight corners. The eight residuals must therefore have total absolute value at least $|\delta|$. Subtracting $\delta(v-\tfrac12)(a'-\tfrac12)(\tfrac12-v')$ from the payoff cancels its cubic coefficient and attains the bound. For a quadratic preserving the ties, the difference across $v$ is affine in $a',v'$. It vanishes at three corners and hence at the fourth. Setting both read-only values to their midpoint attains the new bound.
\end{proof}
CoRe indexes each return by the image that reaches the planner. With $h$ possible writes before a single read during fixed motion, the planner can see the original image or one of $h$ new ones. Even when the polynomial degree grows, only $h+1$ source values are needed.
\section{CoRe under a resource budget}
\label{sec:choice}
\subsection{Learning from matched branches}
\label{sec:learn-option}
The training procedure restores a decision state and runs three first blocks. One consumes commands already in the queue, one replans with the previous image, and one replans with a new image. The queued branch supplies two cache histories with identical physical trajectories. For each branch we restore the successor state, including the object and the gripper, before varying the second decision. This supplies all ten outcomes in Proposition~\ref{prop:classes}.

Let $r_t$ and $g_t$ denote native reward and task success at step $t$. For $K=16$ steps, we fit two sets of contrasts using
\begin{equation}
 U_\beta=\E\left[\sum_{t=1}^{K}(r_t+\beta g_t)\right],
 \qquad \beta\in\{0,7.5\}.
 \label{eq:reward}
\end{equation}
For each $\beta$ we fit the nine coordinates in Eq.~\eqref{eq:readgame} and two first-block gains, from planning on the old image and then acquiring a new one for that plan. The last block uses only these two gains. Count-constrained scheduling uses the $\beta=0$ outputs.

The router sees the task, step, ages, current and stored hand states, eight past and sixteen queued commands, gripper reversals and tracking residuals. It chooses before acquisition. We average targets over two coupled draws at each of 18 states on 36 training goals per task. Each target is divided by $\max(0.12,\mathrm{sd}_{\rm train}(y_j))$ for fitting and rescaled at inference. A shared forest~\cite{etrees} uses 180 randomized trees of depth at most 12, at least 22 samples per leaf and 64 of 128 features per split.
\subsection{How many images must go unused?}
\label{sec:useful}
A write goes unused if another image replaces it before any read or if the episode ends before its first read. Let $T_b$ be the number of blocks. The controller fills both streams at block zero. Let $V,A$ denote their call counts, including initialization. The gaps between successive calls and from the last call to the endpoint are bounded by $H_v,H_a$.

\begin{proposition}[Minimum unused acquisitions]\label{prop:read-cost}
For feasible counts and positive integer gap limits, the minimum number of unused images is $(V-A)_+$ when both calls may run in the same block.
\end{proposition}

\begin{proof}
At most $A$ distinct images can reach a planner. Space the less frequent calls at the starts of intervals whose lengths differ by at most one. Its own gap constraint holds by feasibility. If all intervals meet the other gap limit, run both operations at these starts and insert the remaining calls into free slots.

Otherwise every interval has length at least the other gap limit. Take any feasible schedule of the more frequent stream. If the camera is less frequent, each interval from one acquisition up to the next or the endpoint contains a read. If the planner is less frequent, each interval after a read through the next read contains a write. Initialization supplies the first read. Both constructions use exactly $\min(V,A)$ images.
\end{proof}
\subsection{Choosing the next operation}
\label{sec:quotas}
At a block boundary let $s_v,s_a$ be the ages in blocks since the most recent write and read. A request resets the corresponding age to one at the next boundary. A skip increases it by one. The last image is waiting for its first read precisely when $p=\ind\{s_v<s_a\}=1$. Writing now discards that image, even if the planner reads the new one immediately.

A state $z$ consists of both ages, both remaining quotas and the number of blocks left. For a single stream with $h$ blocks, age $s$, limit $H$ and $r$ requests left, feasibility is equivalent to
\begin{equation}
 s\le H,\quad 0\le r\le h,\quad h\le H-s+rH.
 \label{eq:npaths}
\end{equation}
The first request can follow at most $H-s$ skips. Each request then accommodates one call and up to $H-1$ skips. Distributing the available skips across these gaps proves sufficiency.

Let $z_m$ be the successor after $m=(v,a)$. We compute the minimum residual loss $J$ and the number of minimizing completions $N_*$ by backward recursion over feasible transitions,
\begin{align}
 J(z)&=\min_m\{pv+J(z_m)\},\nonumber\\
 N_*(z)&=\sum_{m:\,pv+J(z_m)=J(z)}N_*(z_m).
 \label{eq:readcount}
\end{align}
At a valid terminal state $J=p$ and $N_*=1$. For each prefix $(m,n)$ let $W_{mn}=N_*(z_{mn})$ if both decisions attain the minimum at their respective states, and zero otherwise. The first action maximizes
\begin{equation}
 Q_m=\tau\log\!\sum_{n:\,W_{mn}>0}
           W_{mn}\exp\!\left(\frac{\widehat U(m,n)}{\tau}\right).
 \label{eq:logcompletion}
\end{equation}
We report $\widehat U$ relative to the queue baseline $B_{00}$. This common shift leaves the maximizing operation unchanged. We exclude actions without a minimizing continuation and use first-block scores at the final decision. Only $m$ executes. At the next boundary, CoRe observes a new hand state and recomputes the scores. This preserves the minimum loss. Temperature $\tau=3.25$ rewards flexibility through the number of feasible completions. At $\tau=0$ the rule selects the largest feasible score.

For $T_b=20$, $H_v=5$, $H_a=4$ and $V=A=10$, the gap limits admit 3,243,871,609 schedules. Only 8,007,356 use every image. Requiring coincident calls leaves 44,803, eliminating every schedule that prepares a view in advance.

\begin{table*}[t]
\centering
\caption{\textbf{Scheduling images and plans on a frozen SmolVLA.} All seven policies run from the same 396 initial states. Each split contains equal numbers of pushing, insertion and opening trials. Hits count episodes reaching the goal at any step. End counts successes at step 160. Return, RGB input in decimal MB and network work in GMAC are per-episode means. Bold marks column optima.}
\label{tab:common17}
\small\setlength{\tabcolsep}{2pt}
\begin{tabular*}{\linewidth}{@{\extracolsep{\fill}}lrrrrrrrrr@{}}
\toprule
&\multicolumn{2}{c}{Initial 300}&\multicolumn{2}{c}{New 96}&\multicolumn{5}{c}{Combined 396}\\
\cmidrule(lr){2-3}\cmidrule(lr){4-5}\cmidrule(l){6-10}
Schedule & Hits & Return & Hits & Return & Hits $\uparrow$ & Return $\uparrow$ & End $\uparrow$ & MB $\downarrow$ & GMAC $\downarrow$\\
\midrule
Attention plateau~\cite{M17} & 193 & 608.55 & 64 & 644.07 & 257 & 617.16 & 195 & 4.702 & 1217.0\\
GeoAAC~\cite{M18} & 208 & 648.34 & 66 & 629.55 & 274 & 643.78 & 213 & 8.863 & 2293.9\\
AAC, 20 draws~\cite{M19} & 206 & 637.50 & 71 & \textbf{686.88} & 277 & 649.47 & 208 & 9.233 & 20468.6\\
Fixed, 32 steps & 198 & 632.48 & 66 & 633.39 & 264 & 632.70 & 209 & \textbf{3.456} & \textbf{894.4}\\
Fixed, 16 steps & 212 & 661.21 & 70 & 662.87 & 282 & 661.61 & 209 & 6.912 & 1788.9\\
Greedy, 10 each & 210 & 661.57 & 68 & 678.21 & 278 & 665.60 & 213 & 6.912 & 1788.9\\
\textbf{CoRe}, 10 each & \textbf{222} & \textbf{684.83} & \textbf{72} & 684.07 & \textbf{294} & \textbf{684.65} & \textbf{225} & 6.912 & 1788.9\\
\bottomrule
\end{tabular*}
\end{table*}

\section{When to acquire and replan}
\label{sec:temporal}
We freeze SmolVLA~\cite{SmolVLA} (revision \texttt{8d82bdf3}) on Meta-World v3 pushing, side insertion and drawer opening~\cite{yu2020metaworld,MW}. We place \texttt{corner2} at $(.75,.075,.70)$ and rotate the $480\times480$ RGB frame by $180^\circ$. From the $8\times8$ feature grid, hand position, gripper opening and instruction, ten denoising steps produce 50 four-dimensional commands clipped to $[-1,1]$.

\paragraph{Interventions.}
Per task we use 36 training and 12 held-out resets (MT1 seeds 412009 and 441359). We branch every eight steps from step 8 through 144. At each of 648 evaluation states, we couple three denoising draws across the ten histories and average within each reset. We use paired 95\% bootstrap intervals, resampling resets within tasks.

Acquiring eight steps before a read improves mean return by 0.633 ($[0.431,0.855]$), with positive gains on 35 of 36 goals (Fig.~\ref{fig:readgame}). Waiting to acquire at that read adds a further 0.173 on average at the same call counts. On 29 of 36 held-out resets, the nine-coordinate forest had lower mean squared error across the sixteen centered returns than a forest refitted without the delayed-read contrast, after averaging errors over five training seeds (Holm-adjusted $p=0.0025$).

\subsection{Closed-loop control}
Episodes run for 160 steps even after success. We count a hit if the task predicate holds at any step and a final success if it holds at step 160. Return sums all native rewards. A reset fixes the initial state and the planning noise at each potential query. We use two sets of 50 resets per task and a third set of 32 per task (MT1 seeds 680321, 734713 and 2917813).

\paragraph{Comparison rules.}
We adapt three methods for choosing how many of the 50 commands to execute. Attention plateau~\cite{M17} selects a horizon from cross-attention entropy. GeoAAC~\cite{M18} uses variation along the denoising trajectory. AAC~\cite{M19} finds the largest increase in cumulative mean entropy over 20 draws and executes the first draw. Fixed intervals acquire and replan together. Greedy maximizes the predicted two-block return over schedules within the budgets and gap limits.
For $V$ images and $P$ plan samples, counting all 20 draws for AAC, we charge $107.6594V+71.2292P$ GMAC and $0.6912V$ MB of RGB input. These logical costs exclude padding, rendering and routing.

\paragraph{Matched computation.}
CoRe ranks first among the seven shared schedules on hits, final successes and return (Table~\ref{tab:common17}). At the same network cost it reaches 12 more goals than 16-step planning and gains 23.04 return ($[8.67,37.89]$). A 32-step interval halves work and costs 30 hits.

\begin{table}[t]
\centering
\caption{\textbf{What changes the schedule?} Ten calls per stream on the first 300 resets. All rows use the same call budgets. End is the percentage successful at the final step.}
\label{tab:abl}
\small
\begin{tabular*}{\linewidth}{@{\extracolsep{\fill}}lrrr@{}}
\toprule
Decision rule & Hits & Return & End (\%)\\
\midrule
All feasible schedules & 197 & 630.96 & 51.00\\
Counts alone & 212 & 661.22 & 52.33\\
First block only & 216 & 668.34 & 54.00\\
Additive first decision & 204 & 644.56 & 54.33\\
Quadratic projection & 221 & 687.03 & \textbf{57.67}\\
Set $\delta=0$ & 222 & 684.88 & \textbf{57.67}\\
Queue continuation & \textbf{223} & \textbf{690.95} & 57.33\\
CoRe & 222 & 684.83 & \textbf{57.67}\\
\bottomrule
\end{tabular*}
\end{table}
\begin{figure*}[t]
\centering
\includegraphics[width=.86\textwidth]{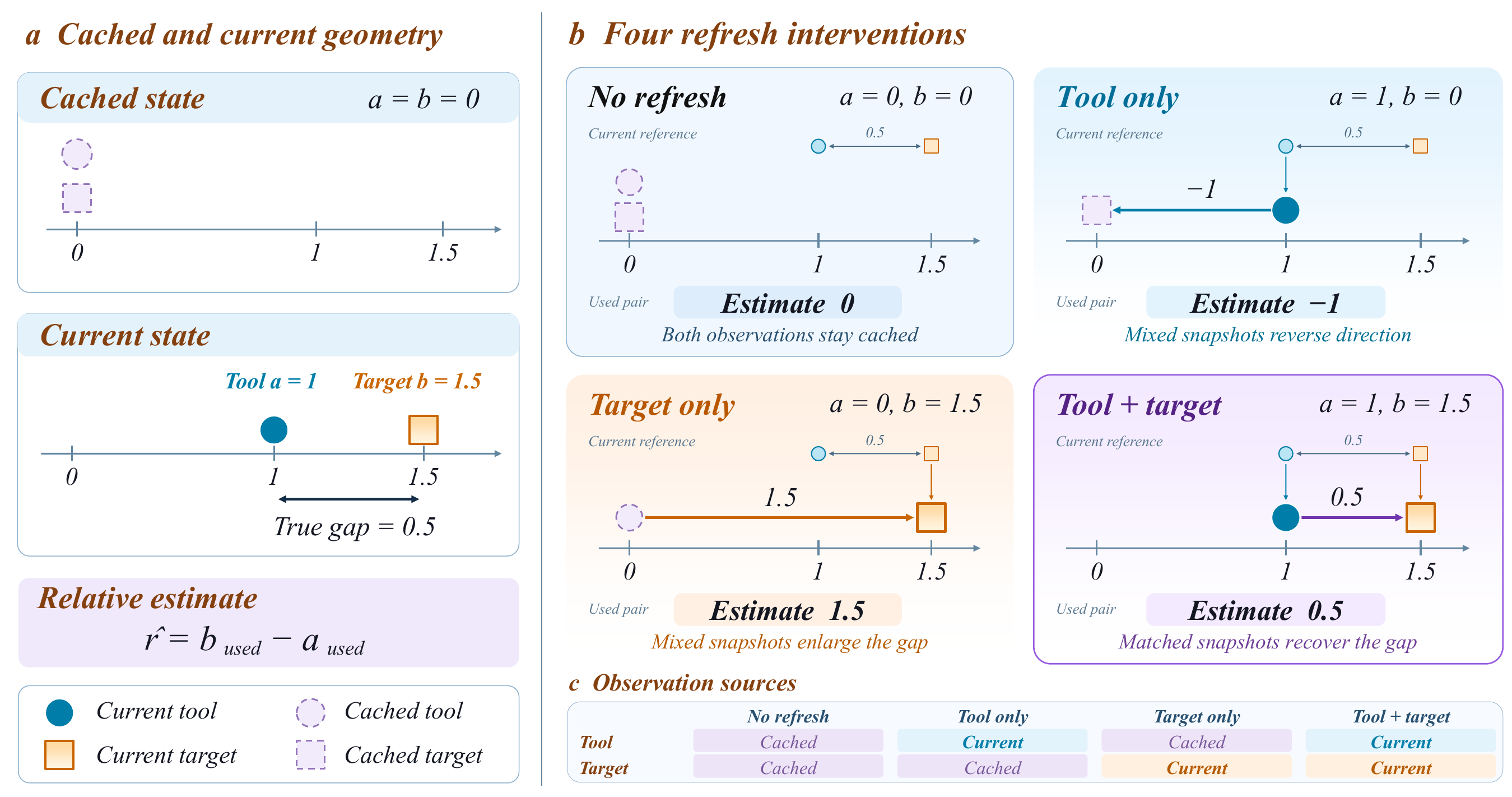}
\caption{\textbf{Why two individually harmful updates can help together.} The cached tool and target positions are both zero. Their current positions are $a=1$ and $b=1.5$. The estimated gap $b_{\rm used}-a_{\rm used}$ is $0$, $-1$, $1.5$ or $0.5$ in the four cases. With a true gap of $0.5$, the corresponding squared errors are $0.25$, $2.25$, $1$ and $0$.}
\label{fig:gap}
\end{figure*}
\subsection{Where the gain comes from}
On the first 300 resets, allowing all feasible completions in Eq.~\eqref{eq:logcompletion} discards 389 of 3,000 images. CoRe uses all 3,000. Holding the scorer and budgets fixed, this change adds 25 hits (8.33 percentage points, 95\% interval $[4.33,12.33]$) and 53.87 return ($[26.01,82.92]$). CoRe alone succeeds on 32 resets, the unrestricted rule alone on seven.

The other rules in Table~\ref{tab:abl} minimize unread images. Counts sets all payoffs to zero. The first-block rule ignores the second block. Adding isolated gains for a joint write and read costs 18 hits, 14 in pushing. The quadratic fit preserves the history ties.

CoRe reads 2,966 images immediately and 34 one block later. Removing $\delta$ changes no hits. Scoring the first choice by $\widehat B_m$ gives 223 hits and 6.12 more return ($[-1.31,15.96]$).

\subsection{When does a delayed read matter?}
At equal quotas, using every image pairs each plan with a distinct write. With at least two blocks left, a write alone ($10$) must be followed by waiting or reading. Its weight in Eq.~\eqref{eq:logcompletion} is
\begin{equation}
 Z_{10}=W_{10,00}+W_{10,01}e^{(\widehat c_{00}+\widehat\delta)/\tau}.
 \label{eq:margin}
\end{equation}
Only $Z_{10}$ depends on $\widehat\delta$. Removing the contrast changes the decision if $Z_{10}$ crosses the largest competing weight. We break ties in the order $00,10,01,11$.

We tested both interfaces on 96 new resets at eight calls per stream. Removing $\widehat\delta$ changed actions on three resets with joint access and 20 when calls occupied separate blocks after initialization. No hit outcome changed. Under serial access, requiring every image to be read delays the earliest new plan by eight steps. Hits fall from 65 to 54 relative to unrestricted scheduling.

\paragraph{Age during execution.}
An image of age $d$ blocks when read accumulates $\ell d+\ell(\ell-1)/2$ blocks of age over a plan lasting $\ell$ blocks. Of 3,400,518 feasible serial schedules, 8,476 use every image and 56 minimize this sum over the episode. On another 96 resets, restricting CoRe to these 56 reduces mean image age from 21.88 to 16.70 steps. Hits rise from 53 to 62, versus 63 without restrictions and 64 for age minimization by counts alone. Return improves on 63 resets, with a mean gain of 76.37 (95\% interval $[-2.33,152.93]$). With joint access, scoring the minimum-age schedules raises hits from 66 to 71 over counts alone.

\paragraph{Replication.}
On the two new sets, ten-call CoRe and the fixed 16-step schedule reach 140 and 139 of 192 goals, respectively. Across all 588 paired resets, CoRe reaches 434 goals versus 421 and gains 21.48 in mean return ($[10.01,33.40]$) at equal network cost.

On the 96-reset split of Table~\ref{tab:common17}, halving both drawer quotas preserves all hit outcomes and cuts total network computation and image bytes by 16.67\%. Mean return changes from 684.07 to 681.39.

\section{Choosing which features survive a read}
\label{sec:exchange}
The temporal game selects which image a plan reads. A partial write gives each position its own last acquisition time. We now choose 32 of 64 positions to replace after dense visual encoding.

The sign of an update can depend on its partner. In the geometric example in Fig.~\ref{fig:gap}, refreshing the tool alone increases the squared gap error by 2. With a current target, the same update removes the remaining error of 1. The difference of 3 measures how much the target changes the value of refreshing the tool. We estimate both effects in action space by varying which other features are current.
\begin{table*}[t]
\centering
\caption{\textbf{Which positions should the robot refresh?} All rules use the same frozen policy. Each renewal replaces 32 of 64 positions, or 64 for full refresh. Push, Insert and Drawer count hits out of 50 resets each. Hit and End give success rates (\%) at any step and at the final step. After each renewal we record mean age in steps and the percentage aged at least 32 steps (Old). Error is two-query action MSE ($\times10^3$) on 96 separate goals. Bold compares equal budgets.}
\label{tab:transfer}
\small\setlength{\tabcolsep}{2pt}\renewcommand{\arraystretch}{1.06}
\begin{tabular*}{\linewidth}{@{\extracolsep{\fill}}llrrrrrrrrr@{}}
\toprule
Rule or variant & Selection signal & Error $\downarrow$ & Push & Insert & Drawer & Hit $\uparrow$ & Return $\uparrow$ & End $\uparrow$ & Age & Old \\
\midrule
VLA-Cache~\cite{M01} & Text-guided protection & 43.616 & 5 & 15 & 36 & 37.33 & 328.70 & 31.33 & 25.6 & 31.46 \\
TTF-VLA~\cite{M02} & Text-guided motion score & 44.230 & 5 & 15 & 42 & 41.33 & 348.13 & 34.00 & 24.6 & 30.46 \\
VLA-Pruner~\cite{M03} & Action and text attention & 30.676 & 34 & 24 & 39 & 64.67 & 559.15 & 44.67 & 27.2 & 33.14 \\
FastVLA~\cite{M04} & Visual--text alignment & 44.145 & 19 & 7 & 0 & 17.33 & 281.89 & 8.67 & 26.0 & 30.92 \\
TVCache~\cite{M05} & Attention head selection & 45.934 & 4 & 15 & 27 & 30.67 & 304.63 & 22.00 & 25.4 & 31.64 \\
DivPrune~\cite{M06} & Farthest point & 37.125 & 25 & 19 & 33 & 51.33 & 461.75 & 39.33 & 20.4 & 24.80 \\
VisPruner~\cite{M07} & Attention and diversity & 38.842 & 16 & 9 & 27 & 34.67 & 340.80 & 29.33 & 19.1 & 22.98 \\
CDPruner~\cite{M08} & Conditional diversity & 41.733 & 3 & 12 & 0 & 10.00 & 180.35 & 4.67 & 25.7 & 30.58 \\
DART~\cite{M09} & Visual and text pivots & 31.563 & 34 & 17 & 32 & 55.33 & 514.97 & 37.33 & 27.5 & 32.30 \\
VisionZip~\cite{M10} & Salience and spaced anchors & 40.575 & 4 & 4 & 0 & 5.33 & 172.47 & 3.33 & 28.5 & 32.92 \\
PruMerge+~\cite{M11} & Grid and attention & 39.569 & 3 & 6 & 0 & 6.00 & 163.51 & 4.67 & 34.0 & 37.73 \\
PACT~\cite{M12} & Density peaks & 39.761 & 10 & 9 & 23 & 28.00 & 290.92 & 22.67 & 24.4 & 28.66 \\
SpecPrune-VLA~\cite{M13} & History and early layers & 45.043 & 4 & 13 & 30 & 31.33 & 308.21 & 26.00 & 24.7 & 30.46 \\
BiSelect~\cite{M14} & Stage I relevance & 45.544 & 6 & 4 & 27 & 24.67 & 280.74 & 22.00 & 27.1 & 31.86 \\
SAPrune~\cite{M15} & Subspace coverage & 42.151 & 22 & 7 & 0 & 19.33 & 275.90 & 8.67 & 27.1 & 32.04 \\
\midrule
CoRe response & Marginal responses & \textbf{28.733} & 36 & 21 & 41 & 65.33 & 589.22 & 46.00 & 26.0 & 31.35 \\
Aligned response & Last written tiles & -- & 36 & 22 & 41 & 66.00 & 595.68 & 44.67 & 24.8 & 30.09 \\
CoRe aligned + age & Accumulated change and age & -- & 40 & 24 & 43 & \textbf{71.33} & \textbf{633.79} & \textbf{50.67} & 5.6 & 0.09 \\
\midrule
Full refresh & All 64 positions & 25.766 & 39 & 27 & 46 & 74.67 & 685.10 & 56.00 & 0.0 & 0.00 \\
\bottomrule
\end{tabular*}
\end{table*}

\subsection{Two reads of one feature grid}
\label{sec:response}
At step $t$ we refresh positions $S$ in a grid of 64 positions $N$ and keep the features from $t-4$ elsewhere. At $t$ and $t+4$ we read this same grid with the recorded hand state. $U_h(S)$ stacks the first four clipped four-dimensional commands at $t+h$. The reference $U_h^*$ uses a fresh image. All masks and the reference share a noise draw at each query, with independent draws across queries. We measure
\begin{equation}
 D(S)=\frac{\|U_0(S)-U_0^*\|^2+
 \gamma^4\|U_4(S)-U_4^*\|^2}{16(1+\gamma^4)} ,
 \label{eq:distort}
\end{equation}
where $\gamma=0.99$. Even $U_4(N)$ uses an image four steps old. The second term measures how well the stored representation supports the next decision.

For position $i$, the control value of a write depends on what the other positions contain. We measure its marginal contribution to a fully stale grid and to a grid with every other position current,
\begin{align}
 l_i&=D(\varnothing)-D(\{i\}),\nonumber\\
 h_i&=D(N\setminus\{i\})-D(N).
 \label{eq:margins}
\end{align}
We average the squared command change over both interventions with the same time weights to obtain $m_i$. The margins measure improvement and $m_i$ measures sensitivity. A shared forest predicts transformed targets from tile changes, cached features, past attention, position, task and hand motion. Min--max scaling $R$ over the 64 positions gives
\begin{equation}
 s_i=\tfrac12 R(\widehat m)_i+\tfrac14 R(\widehat l)_i+
 \tfrac14 R(\widehat h)_i.
 \label{eq:ranking}
\end{equation}
\paragraph{Aligning the score with the cache}
Two consecutive frames can look alike while the stored feature predates both. We compare each current tile with the tile saved at its last write, alongside its stored attention. Before an eight-step renewal, the age in steps at the previous query is $a_i=t-8-\tau_i$, where $\tau_i$ is the capture step. We select the 32 largest values of
\begin{equation}
 s_i^{\rm age}=s_i+0.15\log(1+a_i/4).
 \label{eq:priorage}
\end{equation}
We selected this age weight and alignment among six variants on four development goals per task, breaking ties in hit count by mean return.
\begin{figure*}[t]
\centering
\includegraphics[width=.93\textwidth]{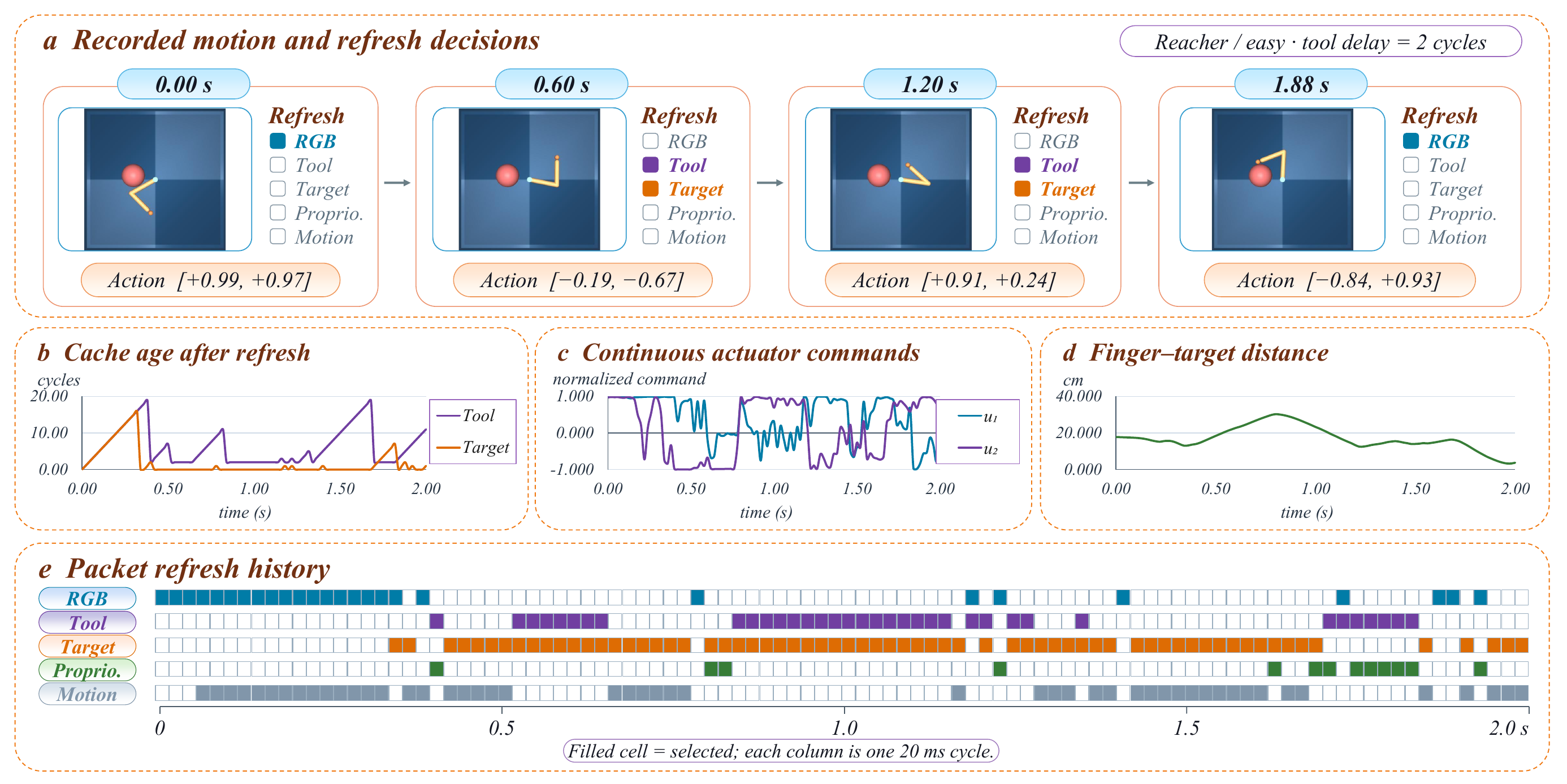}
\caption{\textbf{Reading a delayed observation in Reacher.} In this separate Reacher-easy trace an uncalibrated Pair head selects up to two packets per step. A filled cell marks a selection. The tool crop arrives two steps after capture, so refreshing it resets its age to two steps. The time axis advances by 20\,ms of environment time per step.}
\label{fig:original-delay}
\end{figure*}
\subsection{Closed-loop comparison at 672 writes}
\label{sec:closedV}
All 15 adapted rules compute the dense grid (Table~\ref{tab:transfer}). The budget counts logical replacements. On 50 new resets per task we match query times and noise. Initialization and 19 renewals eight steps apart cost $64+19\cdot32=672$ writes versus 1,280 for full refresh.

With alignment and age, CoRe reaches 107 goals against 97 for VLA-Pruner~\cite{M03}, with 13 and three unique hits. The gains are 6.67 percentage points ($[2.00,12.00]$) and 74.65 return ($[36.32,114.48]$). Across 15 comparisons per endpoint, the largest Holm-adjusted sign-test $p$ is 0.0213 for hits and below $4\times10^{-10}$ for return. Both reach 24 insertion goals, with 16 versus 11 successes at step 160.

\subsection{Host latency and control time}
We replay 108 inputs three times each in random order on an H20, batch size one. We time host RGB or hand state to a resident cache or host action array. Instructions and shared noise are on device. CUDA graphs preserve every output.
\begin{table}[!t]
\centering
\caption{\textbf{Measured host latency on a shared H20.} Median and p95 are in ms. The last columns give percentages completed within 160 and 320\,ms over 324 calls per row.}
\label{tab:qtime}
\small\setlength{\tabcolsep}{2pt}
\begin{tabular*}{\linewidth}{@{\extracolsep{\fill}}llrrrr@{}}
\toprule
Request & Mode & Median & p95 & $\le160$ & $\le320$\\
\midrule
Image & Eager & 41.46 & 77.35 & 100.0 & 100.0\\
      & Graph & 15.01 & 26.21 & 100.0 & 100.0\\
Plan  & Eager & 330.23 & 480.01 & 0.0 & 45.1\\
      & Graph & 119.41 & 202.89 & 78.1 & 99.4\\
Both  & Eager & 365.93 & 550.80 & 0.0 & 24.4\\
      & Graph & 125.73 & 218.97 & 67.6 & 99.4\\
\bottomrule
\end{tabular*}
\end{table}

CUDA graphs reduce median joint latency by 65.64\% and p95 by 60.24\% (Table~\ref{tab:qtime}). At a consumption rate of one command per 20\,ms, eight queued commands span 160\,ms. Only 67.6\% of joint calls finish within that window and none finishes within 20\,ms. The manipulation trials advance by action count.

\section{When the controller stops reading the cache}
\label{sec:movement}
In Reacher~\cite{DMC}, a frozen actor reads a global image, fingertip and target crops, joint history and RGB changes. In the separate trace in Fig.~\ref{fig:original-delay}, the tool crop is already two steps old at its first read.

Before maintenance, CoRe scores the empty set, five singletons and ten pairs. A shared preview predicts eight fingertip displacements per set. Selection balances distance to the target against encoder cost.

Selected packets enter the cache together. Local joint feedback can start with the first valid target estimate. The ninth valid center fixes the estimate. Near the target at low speed, CoRe then packs up to two updates per dispatch by age 19, ahead of the 20-step expiry threshold. Each image costs 6,912 encoder input bytes, compared with 1,024 and 512 for the histories. Early service can force an extra write.

\begin{table}[t]
\centering
\caption{\textbf{Reacher maintenance on 128 paired starts.} Without deadlines, all five schedules give identical actions and rewards with the eight-step forecast, 123 sustained successes and 901.66 mean return. Costs are episode means.}
\label{tab:packed}
\small\setlength{\tabcolsep}{2pt}
\begin{tabular*}{\linewidth}{@{\extracolsep{\fill}}lrrrr@{}}
\toprule
Schedule & Dispatches & MB & GMAC & Active (s)\\
\midrule
Motion clock & 219.85 & 1.8454 & 0.7254 & 1.271\\
Latest scan & 202.16 & \textbf{1.2932} & \textbf{0.4337} & 1.107\\
Minimum bytes & 202.16 & \textbf{1.2932} & \textbf{0.4337} & 1.087\\
Minimum dispatches & \textbf{170.75} & 1.2953 & 0.4343 & 0.962\\
Joint packing & \textbf{170.75} & \textbf{1.2932} & \textbf{0.4337} & \textbf{0.960}\\
\bottomrule
\end{tabular*}
\end{table}
The latest scan rule waits until a packet needs service. Over a horizon of $19q+r$ steps with $0\le r<19$, each full cycle needs all five entries and at least three dispatches. CoRe reserves late slots for the largest feasible packets and packs the rest by deadline.

Joint packing cuts encoder input bytes by 29.92\% and network MACs by 40.21\% relative to motion-triggered scans (Table~\ref{tab:packed}). At equal bytes it saves 15.54\% of dispatches over byte minimization alone ($[13.34,17.66]$\%).

\paragraph{Paced control.}
We also run both difficulties on a CPU with a 20\,ms command period. Updates arriving after 15\,ms leave the cache intact. A missed command deadline holds the previous command.

On 80 new paced starts, joint packing saves 13.37\% of dispatches over the latest scan. Late updates rise from 9.35 to 12.81 per episode. The return difference is $-14.79$ ($[-39.46,3.14]$).

\section{Conclusion}
CoRe measures the value of an image by changing which image a future plan reads at fixed motion. Counting continuations gives a threshold for acting on that value. At equal network cost, CoRe avoids 389 unused images and adds 25 hits in 300 trials. With serial calls, minimizing age throughout execution adds nine hits over enforcing use alone.

\end{document}